\documentclass[letterpaper]{article} 
\usepackage[preprint]{aaai2027}  
\usepackage[hyphens]{url}  
\usepackage{graphicx} 
\usepackage{natbib}  
\usepackage{caption} 
\usepackage{multirow}
\usepackage{algorithm}
\usepackage{algorithmic}
\usepackage{newfloat}
\usepackage{listings}
\usepackage{array}
\newcolumntype{R}{>{\centering\arraybackslash}p{4.2em}}
\DeclareCaptionStyle{ruled}{labelfont=normalfont,labelsep=colon,strut=off} 
\floatstyle{ruled}
\newfloat{listing}{tb}{lst}{}
\floatname{listing}{Listing}

\usepackage{booktabs}
\usepackage{amsmath}
\usepackage{amsfonts}
\usepackage{amssymb}

\title{AeroChrono: A Geometry-Guided Temporal Vision-Language-Action Model for Fine-Grained UAV Flight}
\author{
Kaibo Yang\textsuperscript{1,2,3},
Enze Zhu\textsuperscript{1,2,3},
Xuyang Li\textsuperscript{1,2,3,4},
Wenxiang Huo\textsuperscript{1,2,3},
Yongkang Zou\textsuperscript{1,2,3},\\
Yajie Chai\textsuperscript{4},
Chunlei Meng\textsuperscript{5},
Xiaoxuan Liu\textsuperscript{1,2},
Lei Wang\textsuperscript{1,2},
Zhan Chen\textsuperscript{1,2}\thanks{Corresponding author.}
}
\affiliations{
\textsuperscript{1}Aerospace Information Research Institute, Chinese Academy of Sciences\\
\textsuperscript{2}Key Laboratory of Target Cognition and Application Technology (TCAT)\\
\textsuperscript{3}School of Electronic, Electrical and Communication Engineering,\\
University of Chinese Academy of Sciences\\
\textsuperscript{4}Baidu Inc.\\
\textsuperscript{5}Fudan University
}

\begin{document}

\maketitle

\begin{abstract}
Language-guided fine-grained UAV flight requires translating short instructions and egocentric observations into continuous, precise low-level flight actions. Vision-language-action (VLA) models offer an end-to-end framework by jointly modeling visual observations, language instructions, and control actions. Although each instruction typically describes a compact maneuver, its execution unfolds over time and across changing viewpoints, requiring the policy to jointly model temporal evolution and the cross-view geometry linking observations to the current scene.
To this end, we propose \textbf{AeroChrono}, a temporal VLA model for language-guided fine-grained UAV flight. AeroChrono combines geometry-conditioned visual history with short-horizon future-motion supervision to capture temporal information during continuous flight. Specifically, it expresses historical viewing geometry in the current heading-aligned local frame and retrieves decision-relevant history under a fixed visual-token budget. It further derives multi-horizon displacement and relative-yaw targets from future poses in demonstration trajectories to learn short-term motion trends. The future-motion head is used only during training, while cached historical visual features enable efficient online control at deployment without additional manual annotations. Experimental results demonstrate that AeroChrono achieves a 7.69\% higher success rate (SR) and a 7.67\% higher normalized Dynamic Time Warping (nDTW) than state-of-the-art baselines. Real-world flights further demonstrate AeroChrono's capability for online closed-loop control.
\end{abstract}

\section{Introduction}

Language-guided fine-grained UAV flight requires a system to translate concise natural-language instructions and egocentric observations into continuous and precise low-level flight actions. Unlike aerial vision--language navigation, which primarily focuses on goal-directed navigation in large-scale three-dimensional environments~\citep{liu2023aerialvln}, fine-grained flight emphasizes the accurate execution of local maneuvers such as approaching, retreating, orbiting, passing through, and hovering~\citep{wang2025uavflow}. Vision--language--action (VLA) models provide a natural modeling framework for this task by jointly modeling visual observations, language instructions, and control actions~\citep{brohan2023rt2,kim2024openvla,black2024pi0}.
\begin{figure}[t]
\centering
\includegraphics[width=\columnwidth]{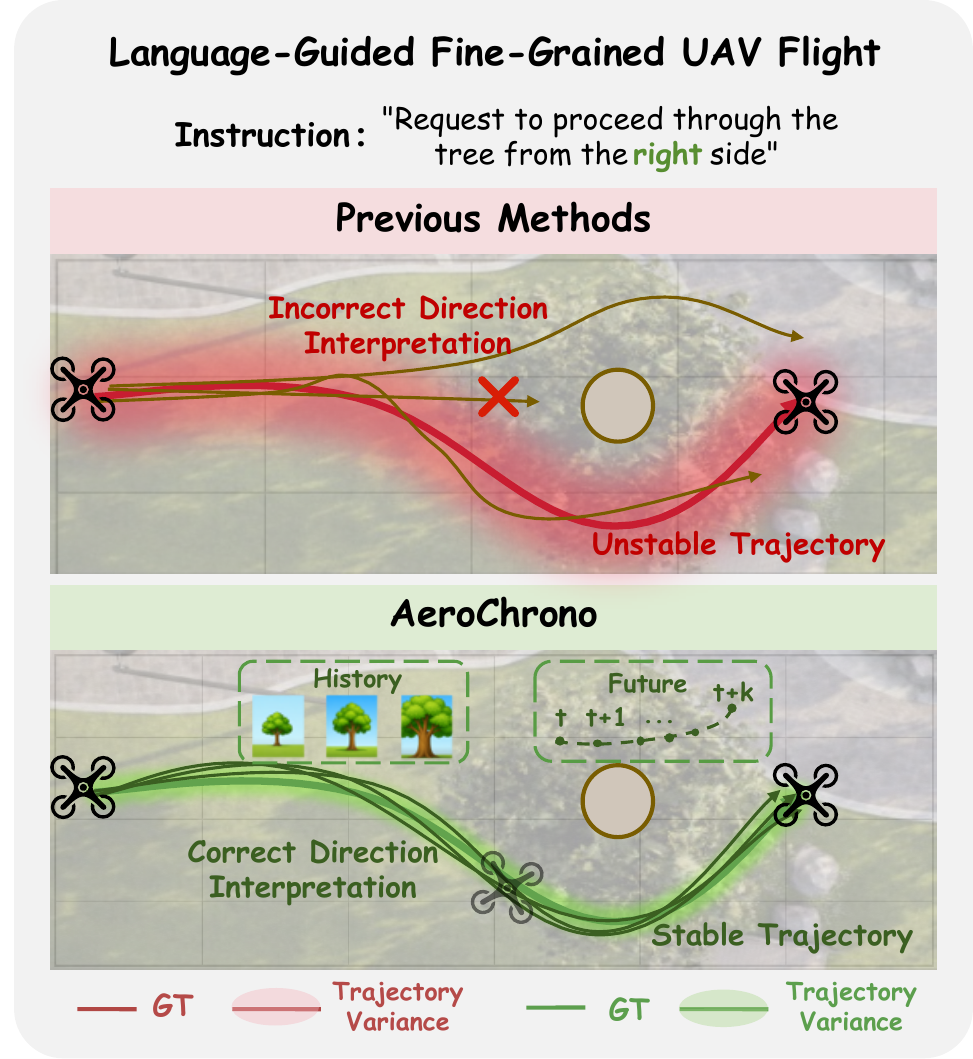}
\caption{Motivation. A single-frame observation is insufficient to determine the execution stage of a maneuver, whereas recent flight history and its geometric relationship to the current viewpoint provide more informative temporal cues.}
\label{fig:motivation}
\end{figure}

Although an instruction typically specifies only a single local maneuver, its execution unfolds over multiple control steps. A single-frame observation captures the current scene and the local spatial relationship between the UAV and its target, but provides limited evidence as to whether the UAV is at the beginning, in the middle, or near the end of the maneuver. For example, visually similar current observations may indicate either that the UAV is still approaching the target or that it has already satisfied the stopping condition. Therefore, in addition to understanding the current scene, the control policy must exploit historical information to infer task progress and short-term motion trends.

Existing studies incorporate historical observations into VLA policies through multi-frame aggregation, memory mechanisms, and context compression, improving model performance on partially observable tasks and tasks with temporal dependencies~\citep{li2026cronusvla,koo2026hamlet,jang2025contextvla,shi2026memoryvla}. However, these methods are predominantly designed for robotic manipulation and encode historical images only according to their temporal order. For a continuously moving egocentric UAV, historical observations are captured from different camera positions and orientations. If historical features are aggregated only along the temporal dimension, cross-view geometric relationships relevant to the current decision may be lost during compression. Prior work has shown that explicitly incorporating 3D positions or aligning observations within a shared spatial coordinate frame can improve the spatial reasoning capabilities of VLA models~\citep{qu2025spatialvla,zhang2025fourDvla}.

Moreover, one-step action supervision alone does not explicitly encourage the model to learn local motion trends. Some methods learn predictive representations by forecasting future visual states~\citep{zhen2024threeDvla,xu2026futurevla}. However, generating future images requires the model to account for substantial appearance information that is irrelevant to control. UAV demonstration trajectories naturally contain the camera pose at every timestep. They can therefore be used to directly construct control-relevant future-motion supervision without additional manual annotation or a separate future-image generation module.

To this end, we propose \textbf{AeroChrono}, a temporal VLA model that jointly leverages geometry-conditioned visual history and future-motion supervision for language-guided fine-grained UAV flight. At each step, AeroChrono uses cached absolute camera poses to express historical viewing geometry in the current heading-aligned local frame, and retrieves decision-relevant cached visual features conditioned on the current observation under a fixed visual-token budget. It further derives multi-horizon local-displacement and relative-yaw targets from demonstration poses to learn short-term motion trends. The future-motion head is removed at inference, while caching historical visual features avoids repeatedly encoding past images during online closed-loop control.

Extensive experiments demonstrate that AeroChrono achieves a 7.69\% higher SR and a 7.67\% higher nDTW than state-of-the-art baselines. Real-world flights further demonstrate AeroChrono's online closed-loop control in unseen scenes without scene-specific fine-tuning.

Our main contributions are summarized as follows:
\begin{itemize}
\item We propose \textbf{AeroChrono}, a temporal VLA model for language-guided fine-grained UAV flight. By representing historical poses in the current heading-aligned local frame and retrieving decision-relevant history conditioned on the current observation, AeroChrono models flight history under a fixed visual-token budget.

\item We introduce an annotation-free future-motion auxiliary objective that derives local-displacement and relative-yaw targets at future horizons from demonstration trajectories, without increasing deployment overhead.

\item We systematically evaluate AeroChrono on UAV-Flow-Sim and a real-world UAV platform. On UAV-Flow-Sim, AeroChrono improves flight success and trajectory quality; real-world flights demonstrate online closed-loop deployment, while feature caching avoids redundant visual-history encoding.
\end{itemize}

\section{Related Work}

\paragraph{Aerial Vision--Language Navigation and Fine-Grained Flight.}
Vision--language navigation grounds instructions in visual observations and actions~\citep{anderson2018vision,krantz2020beyond}. UAV variants additionally address continuous three-dimensional motion, viewpoint changes, and embodiment-specific control~\citep{liu2023aerialvln}. Existing work spans route-level navigation and fine-grained maneuver execution~\citep{sun2026autofly,wang2025uavflow}, with recent systems incorporating long-term context or predictive models for closed-loop flight~\citep{jiang2025longfly,zhao2026worldvln}. AeroChrono targets UAV-Flow, where concise instructions require precise multi-step local control, progress estimation, and stopping. Similar views can therefore correspond to different stages and control decisions.

\paragraph{Historical Context and Geometric Reasoning.}
History mitigates partial observability through recurrent states, trajectory attention, or compressed memory~\citep{hong2021vlnbert,chen2021hamt,pashevich2021episodic,wang2021structured,li2026cronusvla,koo2026hamlet,jang2025contextvla,shi2026memoryvla}. MotionVLA further encodes short video histories as trajectory-field tokens for current-conditioned retrieval~\citep{yuan2026motionvla}. Metric, topological, and shared-coordinate representations expose spatial relationships~\citep{chen2022duet,cartillier2021semanticmapnet,wang2023gridmm,huang2023vlmaps,qu2025spatialvla,zhang2025fourDvla}. For aerial navigation, LongFly compresses multi-view trajectory context, while SpatialFly incorporates implicit 3D priors~\citep{jiang2025longfly,jiang2026spatialfly}. AeroChrono represents cached historical poses in the current heading-aligned local frame and retrieves them conditioned on the current observation, preserving decision-relevant cross-view geometry under a fixed visual-token budget.

\begin{figure*}[t]
\centering
\includegraphics[width=\textwidth]{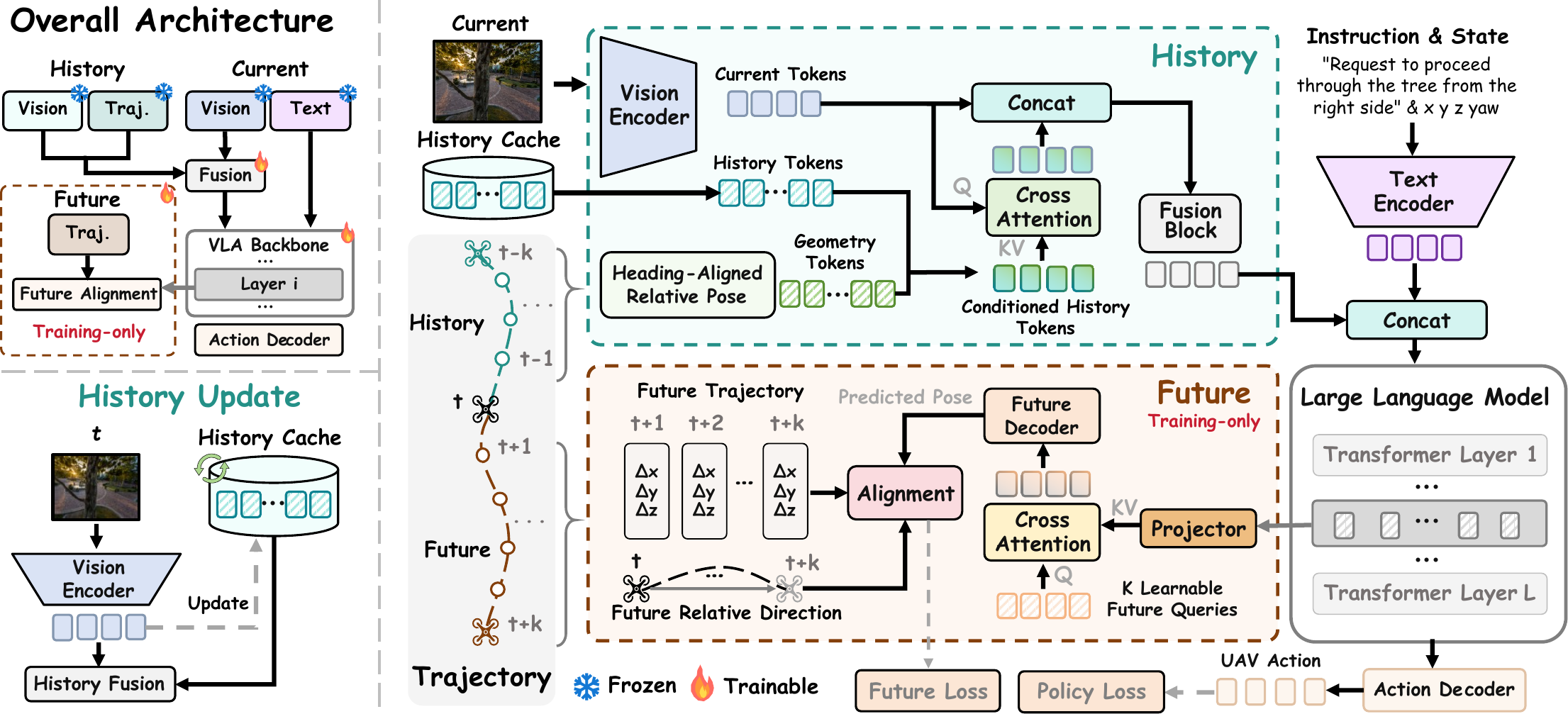}
\caption{\textbf{Overview of AeroChrono.} The current observation retrieves cached historical features using camera centers and patch rays expressed in the current heading-aligned local frame. The retrieved history is fused with the current visual tokens and passed to the VLA backbone for action prediction. During training, an auxiliary future-motion head predicts multi-horizon relative displacement and relative yaw from an intermediate representation. This head is removed at inference, while the visual cache and history-fusion pathway remain active.}
\label{fig:aerochrono-overview}
\end{figure*}

\paragraph{Predictive Learning for Embodied Control.}
Temporal learning can predict short action sequences~\citep{zhao2023act,chi2023diffusion} or future observations and latent states~\citep{koh2021pathdreamer,du2023unipi,bar2025navigation,wu2024gr1,zhen2024threeDvla,xu2026futurevla}. In aerial settings, WorldVLN predicts short-horizon latent transitions, while DynFly models continuous future trajectories~\citep{zhao2026worldvln,jiang2026dynfly}. AeroChrono derives multi-horizon displacement and relative-yaw targets directly from demonstration poses, focusing the auxiliary supervision on motion variables relevant to flight. Combined with geometry-conditioned history, this annotation-free objective links past observations and future motion and is removed at inference.

\section{Method}
\label{sec:method}

This section details the key design of AeroChrono. As illustrated in Figure~\ref{fig:aerochrono-overview}, AeroChrono combines geometry-conditioned history with future-motion supervision in the current heading-aligned local frame, enabling the model to leverage recent observations to explain \emph{how the current view was reached}, while encouraging its representation to capture \emph{how the UAV should move next}.

\subsection{Task Setup}

At control step $t$, the policy receives an egocentric RGB observation
$I_t$, a natural-language instruction $x$, and the UAV state $s_t$.
The associated camera pose is
$c_t=[r_t,\varphi_t,\psi_t,\theta_t]$, where $r_t\in\mathbb{R}^3$
denotes the position and $(\varphi_t,\psi_t,\theta_t)$ denote roll,
yaw, and pitch, respectively. The policy outputs the action
$a_t=[\Delta x_t,\Delta y_t,\Delta z_t,\Delta\psi_t]$, where the
translational components are expressed in the current heading-aligned
local frame and $\Delta\psi_t$ denotes the relative yaw change.

For concise notation, we define the conditioning context as
$\mathcal C_t=(I_{t-H:t},x,s_t)$. The policy parameterized by $\Theta$ generates the four action tokens autoregressively according to
\begin{equation}
p_\Theta(a_t\mid\mathcal C_t)
=
\prod_{i=1}^{4}
p_\Theta(a_{t,i}\mid a_{t,<i},\mathcal C_t),
\label{eq:autoregressive-action}
\end{equation}
where $a_{t,i}$ denotes the $i$-th action token and
$a_{t,<i}=(a_{t,1},\ldots,a_{t,i-1})$ denotes the sequence of
previously generated action tokens. The model is optimized using the
policy loss $\mathcal{L}_{\mathrm{policy}}$. AeroChrono uses the current
observation and the most recent $H$ historical observations during both
training and inference, whereas
the next $K$ poses are used only to construct auxiliary supervision
targets during training. Temporal slots outside the current episode
are excluded using binary masks.

\subsection{Geometry-Conditioned History Fusion}

\paragraph{Heading-aligned viewing geometry.}
At a current or cached timestep $\tau$, the image is processed by the
shared vision tower and visual projector, producing $N$ patch tokens of
width $D$:
\begin{equation}
V_\tau=\{v_{\tau,j}\}_{j=1}^{N}\in\mathbb{R}^{N\times D}.
\end{equation}
At each deployment step, only the newly incoming image is encoded.
Its projected tokens and absolute camera pose are then appended to a
rolling cache for subsequent use.

Historical views are captured from different positions and
orientations, and temporal order alone is insufficient to describe
their geometric relationship to the current observation. For each historical offset $h\in\{1,\ldots,H\}$ and patch index $j\in\{1,\ldots,N\}$, we use the calibrated camera parameters to obtain a unit viewing ray $\bar d_j$ expressed in the UAV body frame. Let
$R_z(\cdot)$ denote rotation about the world vertical axis, and let
$R_{WB,t-h}$ denote the rotation from the historical body frame to the
world frame. We express both the historical camera center and its patch
rays in the current heading-aligned local frame, whose origin is the
current position:
\begin{equation}
\begin{aligned}
o_{t-h\rightarrow t}
&=
R_z(-\psi_t)(r_{t-h}-r_t),\\
d_{t-h\rightarrow t,j}
&=
R_z(-\psi_t)R_{WB,t-h}\bar d_j.
\end{aligned}
\label{eq:relative-geometry}
\end{equation}
The camera-center offset is defined relative to the current
position, while the ray direction preserves the effects of the
historical roll, yaw, and pitch. This representation captures the camera origin and viewing direction of each historical observation in a unified current heading-aligned local frame.

We concatenate the normalized camera-center offset, viewing direction,
and temporal offset to form
\begin{equation}
g_{t-h,j}^{(t)}
=
\left[
o_{t-h\rightarrow t}\oslash\sigma_o,\;
d_{t-h\rightarrow t,j},\;
h/H
\right]
\in\mathbb{R}^{7},
\end{equation}
where $\sigma_o\in\mathbb{R}^{3}$ is the per-axis normalization scale
and $\oslash$ denotes element-wise division. The descriptor is encoded
by $E_G$ and injected with scale $\alpha_G$ into the
visual feature:
\begin{equation}
u_{t-h,j}^{(t)}
=
W_V\operatorname{LN}(v_{t-h,j})
+
\alpha_G E_G\!\left(g_{t-h,j}^{(t)}\right)
\in\mathbb{R}^{D_f}.
\label{eq:geometry-injection}
\end{equation}
Here, $\operatorname{LN}$ denotes layer normalization, $D_f$ is the fusion width, and all $W_{\cdot}$ are learned projections of compatible dimensions. Collecting the patchwise features gives
$U_{t-h}^{(t)}=\{u_{t-h,j}^{(t)}\}_{j=1}^{N}$.
The current view is encoded in the same local frame, with its relative
position and temporal offset set to zero, yielding
$U_t^{(t)}=\{u_{t,j}^{(t)}\}_{j=1}^{N}$. We use these current tokens to
attend over the geometry-conditioned tokens from the previous $H$
observations. Let
$\mathcal{H}_t^{(t)}=\operatorname{concat}_{h=1}^{H}U_{t-h}^{(t)}$
denote the flattened historical token set, and let $m_t^-$ be its
binary validity mask. Using multi-head attention (MHA), the retrieved
motion representation is given by
\begin{equation}
M_t
=
W_M\operatorname{LN}\!\left(
\operatorname{MHA}
\left(
U_t^{(t)},
\mathcal{H}_t^{(t)},
\mathcal{H}_t^{(t)};
m_t^-
\right)
\right)
\in\mathbb{R}^{N\times D}.
\label{eq:history-retrieval}
\end{equation}
This current-conditioned retrieval produces one motion token for each current patch, summarizing motion-relevant evidence from historical observations.

\paragraph{Motion--appearance fusion.}
The geometry-conditioned current tokens are used only as queries for
historical retrieval. To retain the original pathway for current
appearance features, AeroChrono concatenates the retrieved motion
tokens $M_t$ with the unmodified current visual tokens $V_t$, using
learnable type embeddings $e_M$ and $e_V$ to distinguish the two token
groups. The concatenated tokens are then fused by an MLP-Mixer block:
\begin{equation}
F_t
=
\operatorname{Mixer}
\left(
[M_t+e_M;\,V_t+e_V]
\right)
\in\mathbb{R}^{2N\times D}.
\label{eq:history-fusion}
\end{equation}
Here, $\operatorname{Mixer}(\cdot)$ performs residual token mixing
followed by residual channel mixing. The resulting representation
$F_t$ is inserted between the beginning-of-sequence token and the
instruction/state tokens. This design compresses the historical
context from $HN$ tokens into $N$ motion tokens while keeping the VLA
visual prefix fixed at $2N$ tokens, independent of the history-window
length.

\subsection{Short-Horizon Future-Motion Supervision}

History provides retrospective evidence, but one-step action supervision does not explicitly require the shared representation to encode the maneuver's near-future evolution. We therefore derive multi-horizon targets directly from demonstration poses. For each valid offset $k\in\{1,\ldots,K\}$,
\begin{equation}
y_{t,k}
=
\left[
R_z(-\psi_t)(r_{t+k}-r_t),\;
\operatorname{wrap}(\psi_{t+k}-\psi_t)
\right]\in\mathbb R^4.
\label{eq:future-target}
\end{equation}
Here, $\operatorname{wrap}(\cdot)$ maps an angular difference to its
principal signed value. The target represents the cumulative
displacement and relative yaw from the current pose to the $k$-th
future pose, expressed in the same current heading-aligned local frame
as the action. Let $\mu,\sigma\in\mathbb R^4$ denote the per-dimension
mean and scale computed from the training trajectories; the standardized
target is $\tilde y_{t,k}=(y_{t,k}-\mu)\oslash\sigma$.

The auxiliary head reads the eighth-to-last multimodal hidden-state sequence $H_t^{(-8)}$, retaining mature multimodal semantics before the representation becomes specialized for action-token decoding; the layer sweep in Figure~\ref{fig:ablation_hyper} supports this choice. After learned projection $W_F$, $K$ future-horizon queries $Q^F$ cross-attend to the sequence and predict the standardized targets using learned horizon embeddings $e_k^F$:
\begin{equation}
\begin{aligned}
Z_t^F
&=\operatorname{GELU}
\left(W_F\operatorname{LN}(H_t^{(-8)})\right),\\
C_t^F
&=\operatorname{MHA}(Q^F,Z_t^F,Z_t^F),\\
\hat{\tilde y}_{t,k}
&=W_A(C_{t,k}^F+e_k^F).
\end{aligned}
\label{eq:future-decoder}
\end{equation}
The future loss applies Smooth L1 regression to all valid standardized targets. A direction term applies cosine distance to the first three standardized dimensions at every valid horizon with nonzero target translation, and a smoothness term matches the changes between adjacent standardized future targets. The complete objective is
\begin{equation}
\mathcal L
=
\mathcal L_{\mathrm{policy}}
+\lambda_1\mathcal L_{\mathrm{future}}
+\lambda_2\mathcal L_{\mathrm{dir}}
+\lambda_3\mathcal L_{\mathrm{smooth}}.
\label{eq:total-objective}
\end{equation}

The future-motion head shapes the shared representation only during training; its predictions are not passed to the action decoder. Appendix~4 details the losses, target standardization, and validity masks.

\subsection{Training and Online Inference}

AeroChrono is initialized from OpenVLA~\citep{kim2024openvla} and trained jointly with the policy
and future-motion objectives, so the history-fused representation supports
both action prediction and short-term motion awareness.

The history cache is cleared at the start of each episode. At each online
step, AeroChrono encodes only the new image and updates the geometry of
cached frames relative to the current pose. It then retrieves and fuses
decision-relevant history to generate the action tokens. The current
projected visual tokens and camera pose are appended to the rolling cache
after action prediction. The future-motion head is disabled during
inference and adds no deployment-time computation.

\section{Experiments}

We evaluate AeroChrono along four axes: closed-loop accuracy, component contributions, temporal-order sensitivity, and online behavior in simulated and real-world flights.

\begin{table*}[!t]
\centering
\begingroup
\small
\setlength{\tabcolsep}{2pt}
\begin{tabular*}{\textwidth}{@{\extracolsep{\fill}}lcc|*{10}{c}|c@{}}
\toprule
\textbf{Model} &
\textbf{Instruction} &
\textbf{Metric} &
\textbf{Turn} &
\textbf{Move} &
\textbf{Shift} &
\textbf{Rotate} &
\textbf{Surround} &
\textbf{A/D} &
\textbf{Approach} &
\textbf{Retreat} &
\textbf{Pass} &
\textbf{Land} &
\textbf{Average} \\
\midrule
\multirow{4}{*}{Seq2Seq-UAV}
& \multirow{2}{*}{Open}
& SR
& 0.00 & 0.00 & 0.00 & 0.00 & 0.00 & 0.00 & 0.00 & 0.00 & 2.50 & 0.00 & 0.37 \\
&
&
 nDTW
& 0.89 & 0.57 & 2.04 & 0.49 & 2.56 & 1.88 & 0.96 & 1.34 & 0.75 & 0.95 & 1.22 \\
\cmidrule(lr){2-14}
& \multirow{2}{*}{Fixed}
& SR
& 0.00 & 0.00 & 0.00 & 0.00 & 0.00 & 0.00 & 0.00 & 0.00 & 15.00 & 0.00 & 2.20 \\
&
&
 nDTW
& 0.60 & 0.60 & 2.01 & 0.45 & 2.31 & 1.87 & 0.72 & 1.10 & 0.57 & 0.69 & 1.06 \\
\midrule
\multirow{4}{*}{CMA-UAV}
& \multirow{2}{*}{Open}
& SR
& 0.00 & 0.00 & 4.08 & 0.00 & 0.00 & 0.00 & 0.00 & 91.67 & 22.50 & 0.00 & 8.06 \\
&
&
 nDTW
& 8.48 & 2.12 & 2.35 & 0.64 & 3.49 & 2.19 & 2.37 & 6.17 & 10.07 & 2.80 & 4.01 \\
\cmidrule(lr){2-14}
& \multirow{2}{*}{Fixed}
& SR
& 0.00 & 0.00 & 0.00 & 0.00 & 0.00 & 0.00 & 0.00 & 91.67 & 25.00 & 0.00 & 7.69 \\
&
&
 nDTW
& 9.95 & 1.20 & 2.35 & 0.77 & 3.47 & 2.37 & 1.77 & 3.85 & 10.20 & 1.89 & 3.70 \\
\midrule
\multirow{4}{*}{Travel-UAV}
& \multirow{2}{*}{Open}
& SR
& 6.67 & 13.33 & 85.71 & 40.00 & 83.33 & 84.21 & 38.10 & 100.00 & 22.50 & 40.74 & 49.82 \\
&
&
 nDTW
& 12.04 & 4.95 & 48.10 & 23.89 & 62.73 & 55.42 & 11.31 & 14.91 & 14.77 & 9.71 & 23.97 \\
\cmidrule(lr){2-14}
& \multirow{2}{*}{Fixed}
& SR
& 20.00 & 13.33 & 85.71 & 46.67 & 58.33 & 84.21 & 35.71 & 100.00 & 25.00 & 53.70 & 52.38 \\
&
&
 nDTW
& 14.06 & 5.11 & 45.45 & 24.35 & 43.72 & 50.42 & 12.03 & 14.37 & 17.34 & 12.54 & 23.48 \\
\midrule
\multirow{4}{*}{$\pi_0$-UAV}
& \multirow{2}{*}{Open}
& SR
& 80.00 & 80.00 & 40.82 & 60.00 & 75.00 & 15.79 & 71.43 & 100.00 & 62.50 & 72.22 & \underline{62.64} \\
&
&
 nDTW
& 33.84 & 19.44 & 24.93 & 14.19 & 41.85 & 18.71 & 31.58 & 18.40 & 22.51 & 29.31 & 26.09 \\
\cmidrule(lr){2-14}
& \multirow{2}{*}{Fixed}
& SR
& 33.33 & 60.00 & 18.37 & 46.67 & 58.33 & 26.32 & 59.52 & 100.00 & 50.00 & 66.67 & 49.45 \\
&
&
 nDTW
& 11.64 & 13.74 & 8.38 & 12.84 & 20.99 & 22.96 & 24.82 & 38.63 & 15.95 & 24.21 & 18.77 \\
\midrule
\multirow{4}{*}{OpenVLA-UAV}
& \multirow{2}{*}{Open}
& SR
& 100.00 & 100.00 & 97.96 & 6.67 & 100.00 & 100.00 & 35.71 & 91.67 & 32.50 & 37.04 & 61.90 \\
&
&
 nDTW
& 26.15 & 14.99 & 71.49 & 28.55 & 75.51 & 71.74 & 16.90 & 25.86 & 20.45 & 9.10 & \underline{33.51} \\
\cmidrule(lr){2-14}
& \multirow{2}{*}{Fixed}
& SR
& 73.33 & 66.67 & 77.55 & 20.00 & 100.00 & 89.47 & 45.24 & 100.00 & 37.50 & 46.30 & \underline{59.34} \\
&
&
 nDTW
& 20.92 & 19.33 & 66.16 & 14.86 & 75.72 & 68.60 & 19.10 & 34.46 & 19.85 & 16.80 & \underline{33.69} \\
\midrule
\multirow{4}{*}{\textbf{AeroChrono (Ours)}}
& \multirow{2}{*}{Open}
& SR
& 100.00 & 100.00 & 100.00 & 40.00 & 100.00 & 100.00 & 47.62 & 100.00 & 37.50 & 53.70 & \textbf{70.33} \\
&
&
 nDTW
& 22.47 & 15.48 & 75.30 & 41.95 & 75.77 & 76.33 & 29.65 & 55.92 & 29.47 & 16.67 & \textbf{41.18} \\
\cmidrule(lr){2-14}
& \multirow{2}{*}{Fixed}
& SR
& 100.00 & 100.00 & 100.00 & 33.33 & 100.00 & 100.00 & 45.24 & 100.00 & 20.00 & 59.26 & \textbf{68.13} \\
&
&
 nDTW
& 16.69 & 20.66 & 69.73 & 38.37 & 75.05 & 72.36 & 27.83 & 52.98 & 26.42 & 19.15 & \textbf{39.28} \\
\bottomrule
\end{tabular*}
\endgroup
\caption{Closed-loop SR and nDTW (\%; higher is better) on the open-vocabulary and fixed-template UAV-Flow-Sim sets. Best and second-best averages are bolded and underlined, respectively.}
\label{tab:main-uav-flow}
\end{table*}

\begin{figure}[t]
\centering
\includegraphics[width=\columnwidth]{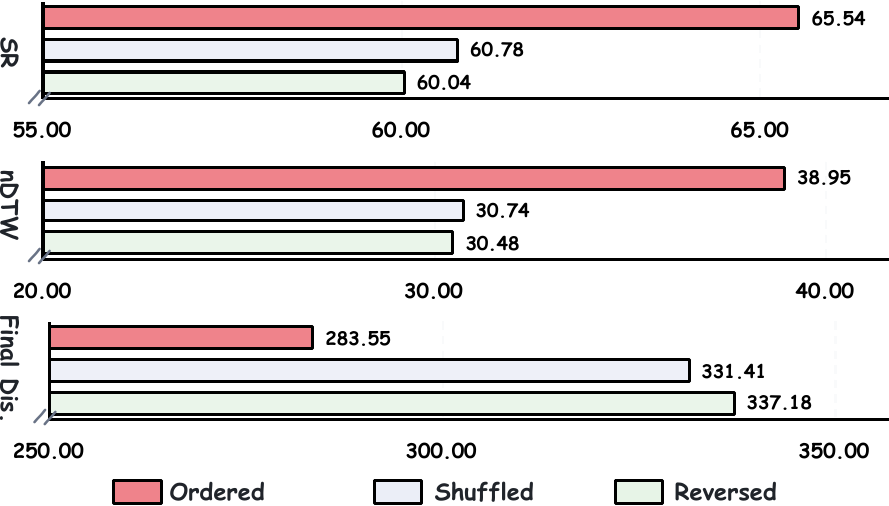}
\caption{Temporal-order diagnostic for the future-only variant. Ordered targets follow $(t+1,\ldots,t+K)$; shuffled and reversed variants corrupt the query-to-horizon assignment. SR and nDTW are in \%, and final distance is in cm.}
\label{fig:ablation_future}
\end{figure}

\begin{figure}[t]
\centering
\includegraphics[width=\columnwidth]{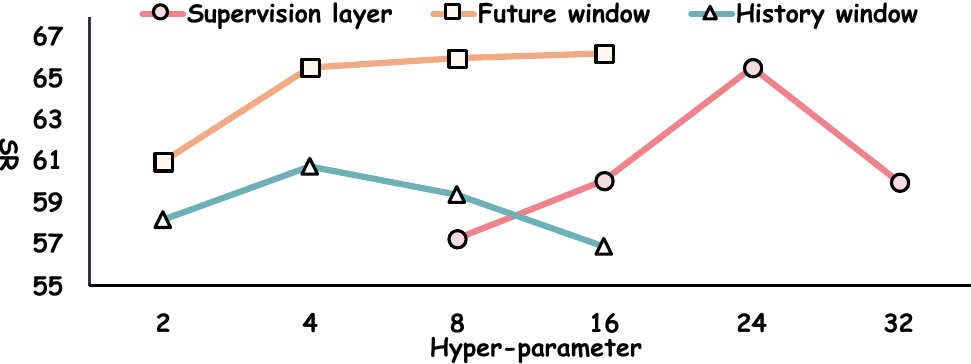}
\caption{Hyperparameter sensitivity on open-vocabulary validation. Varying one factor at a time selects layer 24, a four-step future-motion window, and four history frames.}
\label{fig:ablation_hyper}
\end{figure}

\begin{figure*}[t]
\centering
\includegraphics[width=\textwidth]{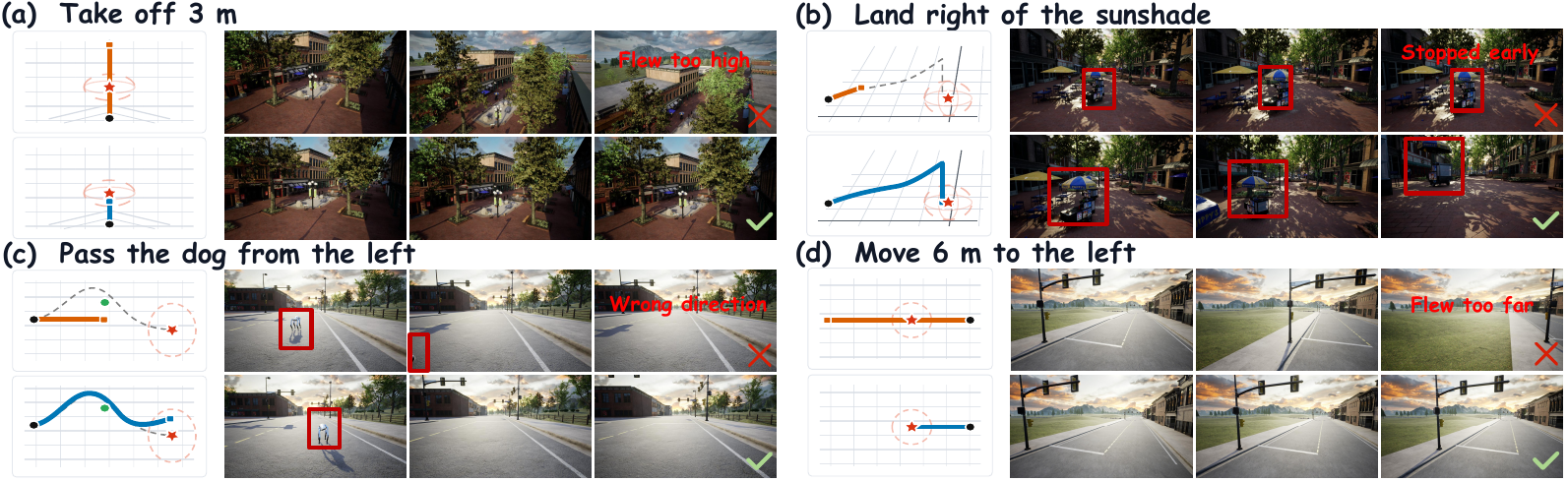}
\caption{Qualitative UAV-Flow-Sim comparison. Each case shows the OpenVLA-UAV (top) and AeroChrono (bottom) trajectory with ego views; red marks a baseline failure and green a successful completion.}
\label{fig:case-analysis}
\end{figure*}

\subsection{Experimental Setup}

\paragraph{Benchmark and metrics.}
UAV-Flow-Sim~\citep{wang2025uavflow} contains 10,109 trajectories and a 273-trajectory test suite spanning ten task families, from primitive ego-motion (Turn, Move, Shift, Rotate, Surround, and Ascend/Descend) to object-conditioned maneuvers (Approach, Retreat, Pass, and Land). These tasks probe translation, orientation and altitude control, object-relative spatial reasoning, and precise stopping. We follow its closed-loop protocol under both fixed-template and open-vocabulary instructions. For each setting, every method runs one rollout on each of the 273 instances from the same prescribed initial state. Success rate (SR) measures instruction completion, while normalized Dynamic Time Warping (nDTW)~\citep{ilharco2019ndtw} measures fidelity to the reference trajectory; both are percentages and higher is better. Formal definitions are provided in Appendix~3.1. Ablations report final-position distance in centimeters, where lower is better.

\paragraph{Baselines.}
We compare Seq2Seq-UAV, CMA-UAV, Travel-UAV, OpenVLA-UAV, and \mbox{$\pi_0$-UAV} under the UAV-Flow adaptations~\citep{wang2025uavflow}. Seq2Seq-UAV and CMA-UAV adapt recurrent VLN policies~\citep{anderson2018vision,krantz2020beyond}, while Travel-UAV adapts a multimodal waypoint predictor~\citep{wang2025traveluav}. \mbox{$\pi_0$-UAV} adapts the flow-matching $\pi_0$ policy to UAV control by using the first task frame as a reference together with the current frame and predicting a continuous 6-DoF action chunk~\citep{black2024pi0,wang2025uavflow}. OpenVLA-UAV is our principal baseline: it shares AeroChrono's VLA backbone, state representation, and action tokenization, but observes only the current frame.

\paragraph{Implementation and training.}
AeroChrono caches four historical observations and uses a four-step future-motion window. The vision tower produces $N=256$ patch tokens per frame, while eight-head history retrieval (width 1,024) supplies a fixed $2N$-token visual prefix. The supervision layer and temporal windows are selected on the open-vocabulary validation split (Figure~\ref{fig:ablation_hyper}). The future-motion head reads from multimodal layer 24 (zero-based), with $(\lambda_1,\lambda_2,\lambda_3)=(0.10,0.02,0.01)$ in Eq.~\ref{eq:total-objective}. Initialized from OpenVLA, AeroChrono jointly optimizes its LoRA parameters~\citep{hu2022lora}, geometry-conditioned history fusion, and future-motion head under the policy and auxiliary objectives. All variants in Table~\ref{tab:aerochrono-ablation} share the initialization, training data, and optimization budget; additional settings are provided in Appendix~3.2.

\paragraph{Real-world flight setup.}
For real-world deployment, AeroChrono is trained on the real-world UAV-Flow demonstrations and evaluated in our own test scenes without scene-specific fine-tuning. We use a DJI Mavic 3E, with model inference running on an NVIDIA RTX 6000 Ada server. A DJI Mobile SDK (MSDK)-based application provides the communication link between the UAV and the inference server.

\begin{table}[t]
\centering
\small
\setlength{\tabcolsep}{2.5pt}
\begin{tabular}{@{}lccc@{}}
\toprule
Method & SR $\uparrow$ & nDTW $\uparrow$ & Dist. $\downarrow$ \\
\midrule
\textbf{AeroChrono} & \textbf{70.33} & \textbf{41.18} & \textbf{259.05} \\
w/o history & 63.37 & 35.74 & 310.53 \\
w/o relative camera geometry & 64.84 & 37.11 & 296.60 \\
w/o future-motion supervision & 60.81 & 32.82 & 339.41 \\
\midrule
history only & 62.27 & 37.15 & 290.79 \\
future only & 65.54 & 38.95 & 283.55 \\
OpenVLA-UAV (frame concat.) & 57.51 & 30.27 & 346.44 \\
\bottomrule
\end{tabular}
\caption{Component ablations on open-vocabulary instructions. Each ``w/o'' variant removes the named component and retains the other two, while each ``only'' variant retains the named component alone. ``Frame concat.'' directly concatenates multi-frame OpenVLA-UAV inputs.}
\label{tab:aerochrono-ablation}
\end{table}

\subsection{Main Results on UAV-Flow-Sim}

\paragraph{Overall comparison.}
Table~\ref{tab:main-uav-flow} shows that AeroChrono performs best under both language settings. It reaches 70.33\% SR and 41.18\% nDTW on open-vocabulary instructions, and 68.13\% SR and 39.28\% nDTW on fixed-template instructions, improving over OpenVLA-UAV by 8.43 and 7.67 percentage points on open-vocabulary instructions and by 8.79 and 5.59 percentage points on fixed-template instructions. These simultaneous gains indicate more reliable maneuver completion and closer adherence to the reference trajectory throughout multi-step execution. \mbox{$\pi_0$-UAV} reaches 62.64\% SR on open-vocabulary instructions and 49.45\% on fixed-template instructions, trailing AeroChrono by 7.69 and 18.68 percentage points, respectively.

\paragraph{Task-level behavior.}
Compared with prior baselines, AeroChrono performs particularly well on maneuvers that require progress estimation and precise stopping, including rotation, landing, and retreat. Its advantages extend to most translation, rotation, and landing tasks under fixed-template instructions.

\begin{figure*}[!t]
\centering
\includegraphics[width=\textwidth]{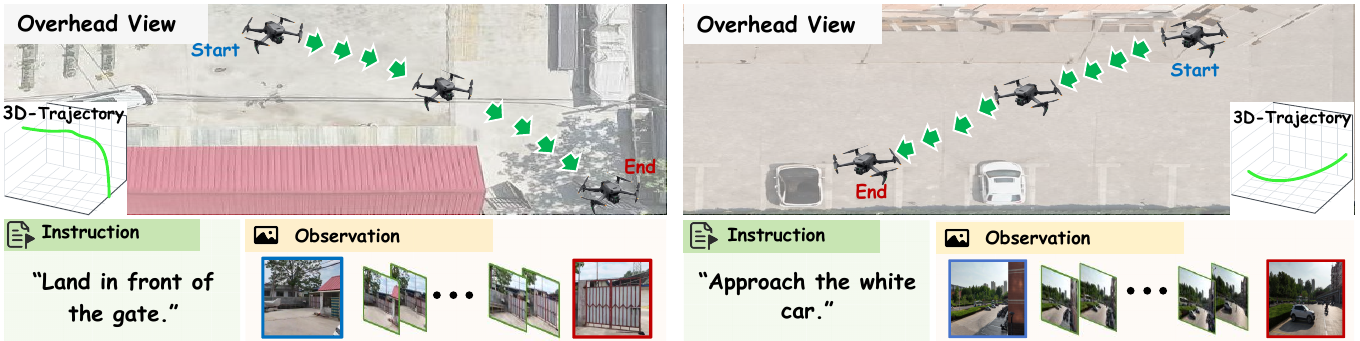}
\caption{Representative successful flights selected from the 20-trial real-world evaluation: ``Land in front of the gate'' (left) and ``Approach the white car'' (right). Each case shows the instruction, ego views, overhead trace, and reconstructed 3D trajectory.}
\label{fig:real-world-case}
\end{figure*}

\subsection{Ablation and Mechanism Analysis}

\paragraph{Complementary temporal components.}
Table~\ref{tab:aerochrono-ablation} reveals complementary roles among the three temporal components. Removing future-motion supervision causes the largest degradation, reducing SR and nDTW by 9.52 and 8.36 percentage points and increasing final distance by 80.36~cm, consistent with its role in learning maneuver progress and stopping. History only and future only both outperform direct multi-frame concatenation, showing the value of structured temporal signals beyond additional visual frames. Future only also outperforms ``w/o history,'' where geometry is retained without historical appearance, while the full model outperforms ``w/o relative camera geometry.'' This interaction indicates that pose-derived geometry is most useful when grounded in historical visual features. The full model performs best, confirming the complementary effects of historical appearance, relative geometry, and future-motion supervision. Fixed-template results in Appendix~5 show the same pattern.

\paragraph{Ordered future motion matters.}
Using the future-only variant, Figure~\ref{fig:ablation_future} compares ordered targets with random horizon permutations and a fixed reverse ordering under the same regression objective. Ordered targets attain 65.54\% SR, 38.95\% nDTW, and 283.55~cm final distance. Random permutation and reverse ordering substantially degrade all three metrics. Random permutation prevents the learned queries from acquiring stable horizon-specific roles, while reversal changes the progression from near-to-far to far-to-near. These results show that a stable near-to-far assignment provides a more effective training signal for encoding maneuver progress and stopping behavior.

\paragraph{Hyperparameter sensitivity.}
Figure~\ref{fig:ablation_hyper} shows the highest SR at zero-based layer 24; gains from longer future-motion windows saturate beyond four steps, while the history curve peaks at four observations before declining, likely due to stale viewpoints. We therefore use layer 24 and set both temporal windows to four.

\subsection{Simulation Case Analysis}

Figure~\ref{fig:case-analysis} localizes failure modes hidden by aggregate metrics. OpenVLA-UAV overshoots the requested displacement in ``Take off 3 m'' and ``Move 6 m to the left,'' while AeroChrono stops near the intended extent. It also completes the approach-to-descent transition in the landing case and preserves the requested object-relative side when passing the dog. These cases support the quantitative finding that geometry-conditioned history improves phase estimation, stopping, and persistent spatial relations. Eighteen additional closed-loop comparisons are provided in Appendix~6.

\subsection{Real-World Deployment and Evaluation }

\begin{table}[t]
\centering

\begin{tabular}{lcc}
\toprule
Method & Visual cache & Latency (ms) $\downarrow$\\
\midrule
OpenVLA-UAV & -- & $120.75 \pm 13.27$ \\
AeroChrono & $\times$ & $161.76 \pm 12.45$ \\
AeroChrono & $\checkmark$ & $143.75 \pm 21.93$ \\
\bottomrule
\end{tabular}
\caption{End-to-end deployment latency per control step. AeroChrono disables its future-motion head online, while geometry-conditioned history fusion remains active.}
\label{tab:inference-efficiency}
\end{table}

\paragraph{Inference efficiency.}
Table~\ref{tab:inference-efficiency} compares end-to-end latency under identical hardware, input resolution, and action decoding, with the future-motion head disabled. Caching is faster than re-encoding history but slower than the single-frame baseline because AeroChrono still updates relative geometry, fuses history, and processes an augmented visual prefix. It therefore reduces temporal-modeling overhead without changing the deployed policy.

\paragraph{Real-world flights.}
We evaluate the cache-based policy on four task families: Approach, Retreat, Land, and Shift. Each task family is evaluated five times, giving 20 real-world flights in total, of which 13 are successful (65\%). The tasks cover target-directed approach and withdrawal, coordinated forward motion and terminal descent, and lateral translation. Figure~\ref{fig:real-world-case} presents two representative successful flights, and Appendix~7 shows two additional successful executions from the same evaluation. In the gate case, the UAV coordinates forward translation, descent, and stopping; in the car case, it continuously adjusts its heading along a curved approach. The ego views and reconstructed trajectories show the progression of both maneuvers in closed loop.

\section{Conclusion}

We presented AeroChrono, a temporal VLA that combines geometry-conditioned history with future-motion supervision. Current-conditioned retrieval preserves decision-relevant history under a fixed token budget, while feature caching supports efficient control. Simulation results show improved trajectory control, while real-world flights demonstrate operation in unseen scenes without scene-specific fine-tuning. The real-world evaluation remains limited in scale and task diversity, and localization errors may affect geometry-conditioned history modeling. Future work will broaden the evaluation and improve robustness.

\bibliography{aaai2027}


\end{document}